\pdfoutput=1
\documentclass[letterpaper, 10 pt, journal, twoside]{IEEEtran}

\usepackage{amsmath,amsfonts}
\usepackage{algorithm}
\usepackage{array}
\usepackage[caption=false,font=footnotesize]{subfig}
\usepackage{textcomp}
\usepackage{stfloats}
\usepackage{url}
\usepackage{verbatim}
\usepackage{graphicx}
\usepackage{cite}

\usepackage{enumitem}
\usepackage{booktabs}
\usepackage{multirow}
\usepackage{algpseudocode}
\usepackage{balance}
\makeatletter
\let\NAT@parse\undefined
\makeatother
\usepackage[hidelinks]{hyperref}

\begin{document}

\title{
DexGS: Learning Dynamic Dexterous Grasping via Large-Scale Reverse Trajectory Pre-Training
}
\author{
Fuqiang Zhao$^{\ast}$,~Wenjun Zhu$^{\ast}$,~and~Qian Liu$^{\dagger}$
\thanks{This work was supported by the National Natural Science Foundation of China (Grant No.~62471086).}
\thanks{$^{\ast}$Equal contribution. $^{\dagger}$Corresponding author: qianliu@dlut.edu.cn.}
\thanks{F. Zhao, W. Zhu, and Q. Liu are with the Department of Computer Science and Technology, Dalian University of Technology, Dalian, China (e-mail: fuqiangzh@mail.dlut.edu.cn; solitary2025@gmail.com).}
}



\maketitle

\begin{abstract}
Dynamic multi-fingered grasping is limited by scarce sequence data and costly planning in high-DoF hand--arm spaces. Synthesizing such data via forward-chaining reinforcement learning often exploits simulation loopholes, yielding unnatural and physically unexecutable hand configurations. To circumvent these limitations, we introduce the Reverse Trajectory Strategy (RTS), an efficient data synthesis framework that generates physically feasible sequences by planning backward from verified, high-quality static grasps. Utilizing RTS, we develop DexGS, a large-scale synthetic dataset of 5 million dynamic multi-fingered grasp-approaching trajectories. To bridge the sim-to-real gap, we propose a pre-training scheme utilizing DexGS. Experimental results demonstrate that pre-training on our synthesized dynamic priors reduces reliance on real-world data---fine-tuning with 25\% of human demonstrations outperforms baselines trained entirely from scratch on full real-world datasets. Furthermore, we develop a goal-free adaptation of MotionNet and deploy it on physical hardware after fine-tuning on the full RealDex set for both tabletop grasping and human-to-robot handover without an explicit target grasp. Code and data are available at~\href{https://github.com/wmtlab/DexGS}{\textit{https://github.com/wmtlab/DexGS}}.
\end{abstract}


\section{Introduction}
\label{sec:intro}

\IEEEPARstart{M}{ulti-fingered} dexterous manipulation is bottlenecked by the complexity of high-DoF motion planning and a scarcity of large-scale dynamic trajectory data. Early research generally focused on static grasping. While optimization-based techniques~\cite{rosales2012synthesis,liu2021synthesizing} and deep generative models~\cite{ho2020denoising,lu2025grasping} have achieved remarkable success in predicting diverse final hand-object poses, they depend on external, search-based motion planners like CuRobo~\cite{sundaralingam2023curobo} or MoveIt~\cite{chitta2012moveit} for execution. In high-DoF dexterous spaces, these traditional planners frequently suffer from inverse kinematics (IK) infeasibility, target mismatch, or prohibitive search latency. This computational bottleneck hinders the direct extension of static pose configurations into continuous, dynamic manipulation sequences.

To bridge this gap and circumvent the limitations of standalone static planning, data-driven sequence networks~\cite{liu2024realdex,wang2025dexh2r} have emerged to directly predict dynamic trajectories. However, the generalization capability of these sequence models is contingent upon the availability of large-scale, high-quality sequential datasets. Currently, such resources remain scarce. 
While synthetic datasets like DexGraspNet~\cite{wang2023dexgraspnet} and its cluttered-scene successor~\cite{zhang2025dexgraspnet2} contain millions of static configurations, they lack temporal sequence information. Conversely, datasets of human teleoperation~\cite{liu2024realdex} provide high-quality trajectories but are costly to scale. Other optimization-based sequencing methods~\cite{ye2025dex1b} rely on predefined static frames, with high computational cost and limited end-to-end modeling capacity. Parallel lines of work also pre-train on large synthetic or hybrid corpora---for example, billion-scale gripper actions for vision-language-action grasping~\cite{deng2025graspvla} and human-seeded hybrid manipulation data~\cite{xu2025dexcanvas}---but address different embodiments and skills than multi-fingered grasp-approaching trajectory synthesis.

\begin{figure}[t]
    \centering
    \includegraphics[width=\columnwidth]{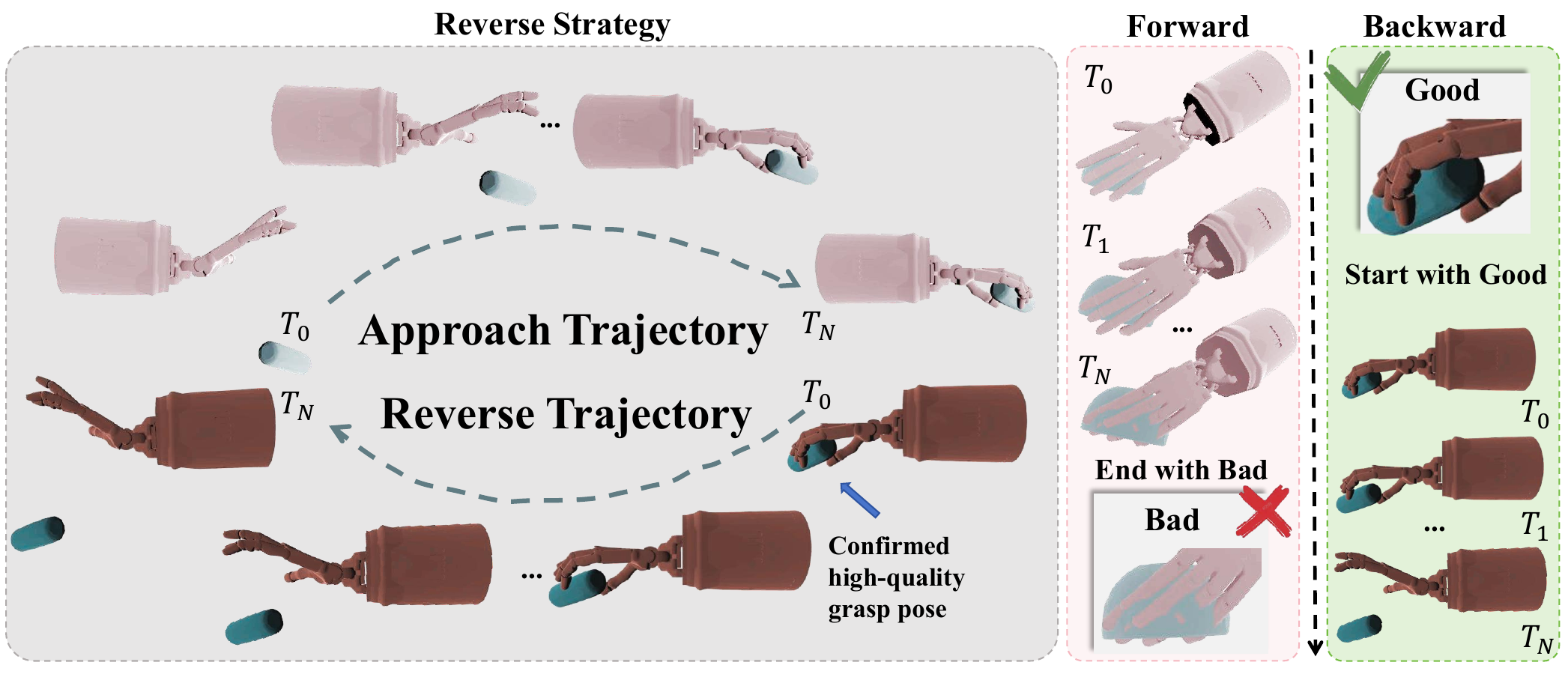}
    \caption{Comparison of our proposed reverse strategy and the conventional forward approach. While forward synthesis struggles to guarantee a valid terminal grasp, our strategy initializes from a verified, high-quality grasp pose and synthesizes the approach trajectory in reverse, preserving a valid terminal grasp by construction.}
    \label{fig:teaser}
    \vspace{-0.5cm}
\end{figure}

Furthermore, alleviating this data scarcity by synthesizing dynamic sequences via conventional forward-chaining reinforcement learning (RL) is challenging. In high-DoF spaces, forward exploration is highly susceptible to the curse of dimensionality and sparse reward signals. Without dense human priors or strict kinematic constraints, RL agents frequently exploit simulation loopholes to maximize rewards. This optimization anomaly typically converges to unnatural, erratic hand postures—such as joint hyper-extension or distorted finger contortions—that are physically unexecutable on real robotic hardware.

To bypass the exploration traps of forward chaining, we introduce the \textbf{Reverse Trajectory Strategy (RTS)}, an efficient data synthesis framework that constructs large-scale sequences for dexterous grasping. As illustrated in Fig.~\ref{fig:teaser}, rather than exploring from an arbitrary initial state, RTS starts from verified, high-quality static grasps and plans backward to the approach phase. Planning backward from a goal is established in reinforcement learning~\cite{liu2025backward}; RTS instead physically simulates a retreat from a verified grasp and reverses the resulting sequence in time. This yields both a stable terminal grasp and efficient data generation. With RTS we construct \textbf{DexGS}, a large-scale synthetic dataset of 5 million physically plausible dynamic multi-fingered grasp-approaching trajectories---among the largest resources of its kind.

To translate these simulated trajectories into real-world utility, we propose a pre-training scheme. Using DexGS to learn dynamic priors, the sequence model reduces reliance on scarce real-world robotic demonstrations. Experimental results show that pre-training on DexGS followed by fine-tuning with 25\% of real-world human demonstration data outperforms baselines trained from scratch on full real-world datasets. For deployment, we adapt the MotionNet fine-tuned on 100\% RealDex into a goal-free variant that performs tabletop grasping and handover without an explicit target grasp.

The main contributions of this work are summarized as follows:
\begin{itemize}
    \item \textbf{A novel Reverse Trajectory Strategy (RTS)} that overcomes the drawbacks of forward-chaining RL and enables efficient, large-scale synthesis of physically feasible grasp sequences by planning backward from physically validated, high-quality static grasp configurations.
    \item \textbf{The DexGS Dataset}, a large-scale synthetic collection of 5 million dynamic multi-fingered grasp-approaching trajectories for data-driven robot learning.
    \item \textbf{A Sim-to-Real Pre-training Scheme} that leverages DexGS to extract dynamic priors, reduces reliance on real-world human demonstrations, and transfers to physical hardware for goal-free tabletop grasping and handover.
\end{itemize}

\begin{figure*}[ht]
    \centering
    \includegraphics[width=0.9\textwidth]{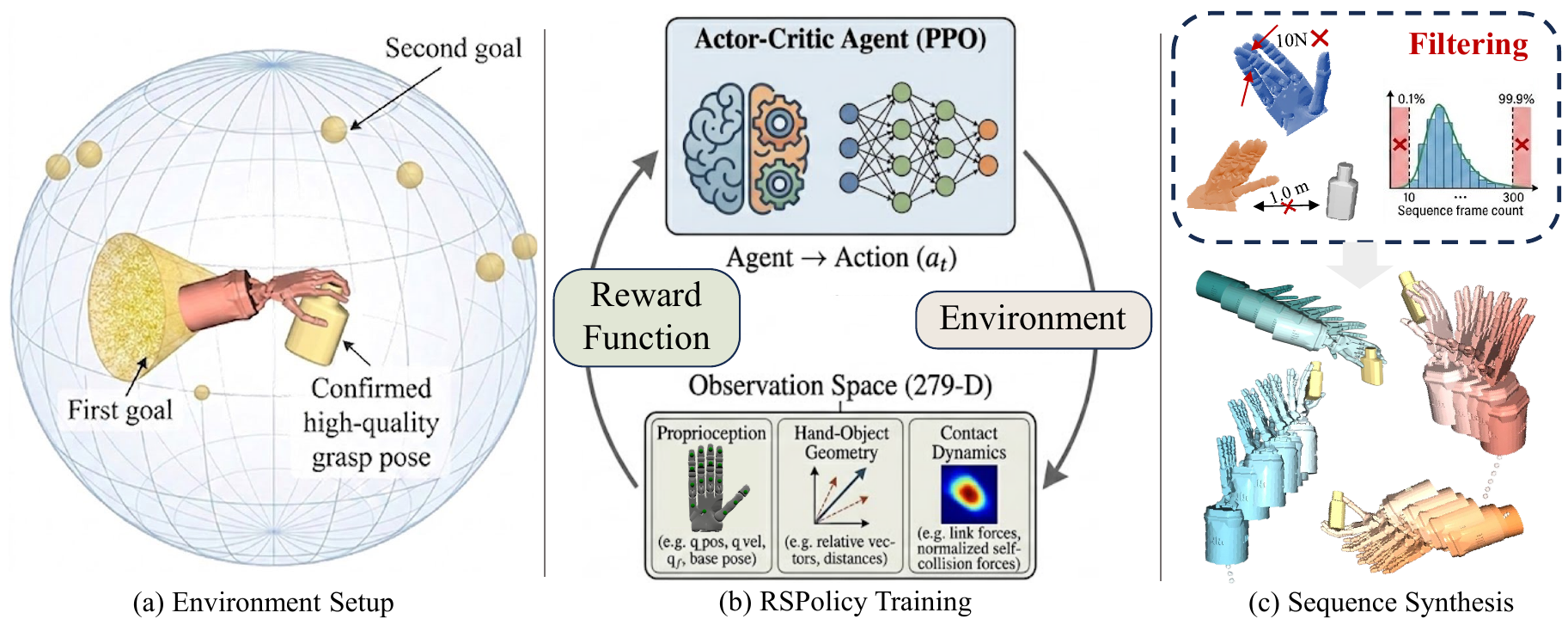}
    \caption{Overview of the proposed Reverse Trajectory Synthesis framework. (a) Environment setup featuring a dual-target configuration ($\mathbf{p}^{1}_g$ and $\mathbf{p}^{2}_g$), initiating from a physically validated, high-quality static grasp. (b) The RSPolicy training architecture powered by PPO, guided by a densely shaped reward function that enforces strict safety constraints, precise kinematic alignment, and motion smoothness to guarantee physically plausible trajectories. (c) Large-scale sequence synthesis and filtering, where raw trajectories are refined under rigorous physical and temporal constraints to construct the final DexGS dataset.}
    \label{fig:overview}
\end{figure*}

\section{Reverse Trajectory Synthesis}
\label{sec:reverse_synthesis}

An overview of our Reverse Trajectory Strategy (RTS) is illustrated in Fig.~\ref{fig:overview}. RTS relies on the geometric and collision-free reversibility between the approaching and retreating processes. Since a safe departure shares equivalent spatial boundary conditions with a plausible approach—namely, proper orientation alignment and strict non-collision states—exploiting this reversibility effectively inverts long-horizon forward planning into a well-conditioned reverse synthesis task.

Generalizable sequence models require large-scale training data, but real-world acquisition is expensive. In simulation, standard forward planning of high-DoF trajectories suffers from extreme sample inefficiency due to intricate contact dynamics and sparse rewards~\cite{de2021robotic}, failing to yield the large datasets needed for pre-training. Conversely, acquiring high-quality static grasp configurations is highly accessible via datasets like DexGraspNet~\cite{wang2023dexgraspnet}. 

Using these verified stable poses as deterministic initial states, we simulate the retreating process backward in time. To enforce strict orientation and collision-avoidance constraints, we formulate this synthesis as a reinforcement learning problem to train the \textbf{RSPolicy} (\textbf{R}everse \textbf{S}equence \textbf{Policy}). By leveraging physics-based contact and joint-limit feedback, RSPolicy generates dynamically plausible sequences. This reverse-synthesis approach uses simulation scale to build a pre-training corpus that reduces reliance on real-world human demonstrations.

\vspace{-0.2 cm}
\subsection{Environment Setup}

Leveraging the physically validated static grasp poses as flawless initial configurations ($t=0$), the robotic hand is driven by the learned RSPolicy to initiate its reverse trajectory inside the simulator. As detailed in the environment configuration module of Fig.~\ref{fig:overview}a, our setup utilizes a specialized dual-target configuration. This design is explicitly structured to regulate the hand's decoupling velocity profile and guarantee a safe exit from the object's local geometry before entering open space.

The primary target, $\mathbf{p}^{1}_g$, is positioned $0.1$--$0.4$~m from the end-effector base, sampled along the object's principal approach vector. To encourage trajectory diversity and prevent the policy from overfitting to a single straight path, we introduce spherical noise with a maximum angular deviation of $45^\circ$ using a polar coordinate transformation. The secondary target, $\mathbf{p}^{2}_g$, is uniformly sampled on a broader spherical surface with a $1$~m radius centered at the object. The introduction of $\mathbf{p}^{1}_g$ ensures that the RSPolicy first prioritizes a straight, collision-free detachment from the object, while $\mathbf{p}^{2}_g$ compels the system to plan a complete, long-horizon macro-trajectory into full free space.

\vspace{-0.2 cm}
\subsection{Success and Termination Criteria}

A trial is labeled as a \textbf{success} only if the robotic hand reaches within $2$~cm of $\mathbf{p}^{2}_g$ and maintains a stationary, open-hand configuration for $10$ consecutive simulation steps. 

To ensure training stability and safety, an episode is \textbf{terminated} immediately if any of the following physical safety limits are exceeded: 
\begin{itemize}
    \item \textbf{Contact Force Violation:} The magnitude of contact forces—arising from either object interaction or self-collision—exceeds $10.0$~N. This threshold is employed to filter out unstable impulsive dynamics and promote the learning of smooth, non-disruptive trajectories.
    \item \textbf{Joint Velocity Limit:} Any joint angular velocity exceeds $10.0$~rad/s, preventing aggressive or non-physical jerky motions.
\end{itemize}
The $10.0$~N threshold is specifically chosen to filter out impulsive dynamics, thereby promoting trajectory smoothness. Failed episodes, whether due to a timeout or a violation of the aforementioned safety constraints, receive a penalty reward of $-1$ to provide clear negative feedback to the agent.

\vspace{-0.2 cm}
\subsection{Reward Function}
\label{reward}

Based on reward shaping theory~\cite{ng1999policy}, we design a dense reward function that provides immediate, fine-grained feedback, ensuring the retreating hand strictly adheres to the physical constraints. To achieve this, the total reward is formulated as a composite function encompassing three primary aspects: safety penalties, kinematic task guidance, and motion smoothness. To map unbounded physical quantities to bounded rewards, we frequently apply a shaping function $\mathcal{K}(x, c) = 1 - \tanh(c \cdot x)$.

\textbf{Safety Penalties:} We compute collision forces $f^{\mathrm{lo}}$ (hand-object) and $f^{\mathrm{ll}}$ (self-collision) via the physics engine. The force penalty is defined as $r_\text{force} = -\tanh(3 \sum f^{\mathrm{lo}}) - \tanh(3 \sum f^{\mathrm{ll}})$. Additionally, to prevent joint limit violations, we apply a sparse penalty $r_{\text{exceed}} = -1$ if any joint position $q$ falls outside its safe range $[\mathbf{q}_{\text{low}}, \mathbf{q}_{\text{high}}]$.

\textbf{Kinematic Task Guidance:} This module guides the spatial trajectory. (1) Distancing: $r_{\text{away}} = \min(\overline{d}/0.1, 1)$, where $\overline{d}$ is the mean distance from hand contact points to the object. The indicator $\mathbb{I}_{\text{away}} = 1$ triggers when $r_{\text{away}}$ caps at $1$. (2) Goal-reaching: $r_\text{goal} = \mathbb{I}_{\text{away}} \cdot (2 - \min(\| \mathbf{p}_a - \mathbf{p}_g \|, 2) + 2 \cdot \mathbb{I}_{\text{first}})$, where the active target $\mathbf{p}_g$ transitions from $\mathbf{p}^1_g$ to $\mathbf{p}^2_g$ once the first is reached ($\mathbb{I}_{\text{first}} = 1$). (3) Palm alignment: We define a base reward $r_{\text{dir}}^{\text{base}} = \mathcal{K}(\theta_{\text{normal}}/\pi, 5)$, where $\theta_{\text{normal}}$ is the palm alignment angle. The final direction reward is conditionally scaled to allow fine-grained adjustments near the object: $r_{\text{dir}} = r_{\text{dir}}^{\text{base}} \cdot [\mathbb{I}_{\text{away}} + 0.5 \cdot (1 - \mathbb{I}_{\text{away}})]$. (4) Open configuration: $r_{\text{open}} = \mathcal{K}(\overline{|q|}, 5)$ encourages maintaining a zero-position state.

\textbf{Motion Smoothness:} To prevent jerky movements, $r_{\text{action}} = \mathcal{K}(\overline{\left| \dot{q} \right|}, 1/3)$ penalizes high joint angular velocities. Furthermore, a static reward $r_{\text{static}} = \mathbb{I}_{\text{second}} \cdot \mathcal{K}(\overline{|v|}, 1/2)$ is activated to encourage a stable stationary state, where $v$ is the generalized velocity and $\mathbb{I}_{\text{second}} = 1$ when the hand is within $2$~cm of $\mathbf{p}^2_g$.

The final reward function is formulated as a weighted sum:
\begin{equation}
\begin{aligned}
r = &\ w_{\text{force}} r_{\text{force}} + w_{\text{action}} r_{\text{action}} + w_{\text{static}} r_{\text{static}} + w_{\text{exceed}} r_{\text{exceed}} \\
    & + \mathbb{I}_{\text{nc}} (w_{\text{away}} r_{\text{away}} + w_{\text{dir}} r_{\text{dir}} + w_{\text{goal}} r_{\text{goal}} + w_{\text{open}} r_{\text{open}})
\end{aligned}
\end{equation}
where $\mathbb{I}_{\text{nc}}$ is an indicator that equals $0$ when collision forces are detected and $1$ otherwise. This temporarily disables task rewards to prioritize safety during collisions. The weighting coefficients ($\boldsymbol{w}$) are detailed in Table~\ref{tab:reward_weights}.

\begin{table}[htbp]
\setlength{\abovecaptionskip}{0.02cm}
\centering
\caption{Reward Component Weights}
\label{tab:reward_weights}
\resizebox{0.9\columnwidth}{!}{
\begin{tabular}{lc}
\toprule
\textbf{Reward Component} & \textbf{Weight ($\boldsymbol{w}$)} \\
\midrule
Collision avoidance reward ($r_{\text{force}}$) & 3.0 \\
Action smoothness reward ($r_{\text{action}}$) & 0.2 \\
Static reward ($r_{\text{static}}$) & 1.0 \\
Exceedance penalty ($r_{\text{exceed}}$) & 5.0 \\
Distance reward ($r_{\text{away}}$) & 1.0 \\
Direction reward ($r_{\text{dir}}$) & 0.5 \\
Goal reward ($r_{\text{goal}}$) & 1.0 \\
Open configuration reward ($r_{\text{open}}$) & 1.0 \\
\bottomrule
\end{tabular}
}
\end{table}

\vspace{-0.2 cm}
\subsection{Observation Space}

The observation space comprises 279 dimensions, meticulously designed to encompass the essential kinematic, dynamic, and geometric information required for dexterous grasp sequence generation. To facilitate structured learning, we logically categorize the state variables into three distinct groups: proprioception (incorporating task goals), hand-object geometry, and contact dynamics. The detailed configuration is summarized in Table~\ref{tab:obs_space}.

\begin{table}[!b]
\centering
\caption{Composition of the 279-Dimensional Observation Space.}
\label{tab:obs_space}
\resizebox{\columnwidth}{!}{
\begin{tabular}{@{}lp{0.65\linewidth}@{}}
\toprule
\multicolumn{1}{l}{\textbf{Category}} & \multicolumn{1}{c}{\textbf{Features (Dimensions)}} \\ 
\midrule
\textbf{Proprioception} & Joint positions (24), joint velocities (24), joint forces (24), input actions (24), hand base pose (7), hand linear velocity (3), hand angular velocity (3), hand base and goal 3D positions (6) \\ 
\midrule
\textbf{Hand-Object Geometry} & Hand and object 3D positions (6), hand-to-object direction vectors (51), hand-to-object distances (17), palm-to-object direction (3), palm direction (3), palm alignment angle (1) \\ 
\midrule
\textbf{Contact Dynamics} & Normalized link forces on objects (23), normalized self-collision forces (60) \\ 
\bottomrule
\end{tabular}
}
\end{table}

\vspace{-0.2 cm}
\subsection{Implementation Details}

Our approach employs the Proximal Policy Optimization (PPO) algorithm~\cite{schulman2017proximal} for policy learning. All experiments are conducted in the ManiSkill3~\cite{taomaniskill3} environment, powered by the SAPIEN~\cite{Xiang_2020_SAPIEN} physics engine. We utilize $1024$ parallel training environments with an episode horizon of $200$ steps. 

The policy network is parameterized as a $4$-layer multi-layer perceptron (MLP) with hidden dimensions of $\{512, 512, 256, 256\}$ and ReLU activations. To enhance training stability, observation normalization is applied alongside an adaptive step-size sampling mechanism that dynamically adjusts the rollout steps between $5$ and $50$ based on training progress.

For advantage estimation, we employ Generalized Advantage Estimation (GAE)~\cite{schulman2015high} with a decay parameter $\lambda = 0.9$ and a deliberately low discount factor $\gamma = 0.8$. Unlike typical RL setups that adopt a higher discount factor (e.g., $0.99$) for long-horizon planning, this myopic configuration strictly forces the agent to prioritize immediate kinematic constraints and collision avoidance over distant terminal rewards. The value function shares feature extraction layers with the policy network but utilizes a separate output head. Optimization is performed using the RAdam optimizer~\cite{liu2019variance} with a learning rate of $1\times10^{-4}$ and an entropy coefficient of $5\times10^{-4}$ to encourage sufficient policy exploration.

\subsection{Post-Synthesis Filtering}
\label{filtering_details}

Using the trained RSPolicy, we generate four rollouts from each of the $1.32$ million verified static grasps in DexGraspNet~\cite{wang2023dexgraspnet}, with each rollout using a randomized dual-target setting. This procedure yields $5.28$ million raw rollouts and produces different retreat paths from the same terminal grasp. We then apply the following three filtering criteria (Fig.~\ref{fig:overview}c):

\begin{enumerate}[leftmargin=*]
    \item \textbf{Safety and Success Filtering}: We discard episodes where the hand fails to reach the primary target, or where any joint contact force exceeds 10.0~N at any frame, retaining only safe and successful trajectories.
    
    \item \textbf{Displacement-based Filtering}: We compute the relative displacement $\|\boldsymbol{T}^{h}_o\|$ between the hand and the object at each frame. Frames exceeding a distance threshold of $1.0$~m are excluded, as they provide limited meaningful information for grasp analysis.
    
    \item \textbf{Sequence Length Filtering}: We discard remaining sequences with total frame counts outside the $0.1$st--$99.9$th percentile range, eliminating outliers~\cite{pertsch2025fast} to ensure temporal consistency.
\end{enumerate} 

Together, these criteria remove failed or unsafe episodes, exclude uninformative distant frames, and reject temporal outliers. The resulting DexGS dataset contains approximately $5$ million trajectories. Each retained rollout contributes one trajectory; removed frames do not create additional samples, and subsequences or sliding windows are not counted separately.

\section{Experiments}

The primary objective of our evaluation is to validate the Reverse Trajectory Strategy (RTS) as a scalable, high-yield data engine for dexterous manipulation. To this end, our experiments are designed to answer three core questions: 
\begin{itemize}[leftmargin=*]
\item \textbf{Data Synthesis Efficiency:} How does the reverse-planning approach overcome the exploration bottlenecks of a conventional forward RL setup?
\item \textbf{Spatiotemporal Diversity:} How does our synthesis policy ensure comprehensive kinematic coverage and structural diversity compared to existing datasets?
\item \textbf{Sim-to-Real Transfer Efficacy:} How effectively do our synthesized dynamic priors (DexGS) reduce the reliance on costly real-world human demonstrations?
\end{itemize}

\begin{figure}[t]
    \centering
    \subfloat[Training efficiency]{
        \includegraphics[width=0.97\columnwidth]{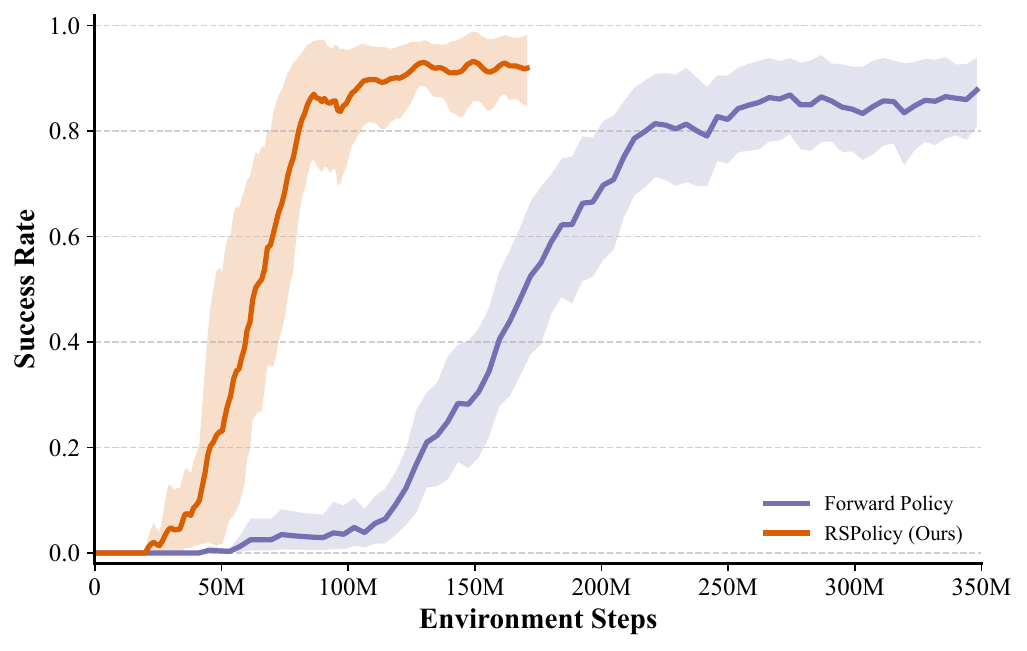}
        \label{fig:forward_vs_reverse_a}
    }
    \par\vspace{0cm}
    \subfloat[Kinematic anomalies of the ForwardPolicy]{
        \includegraphics[width=0.97\columnwidth]{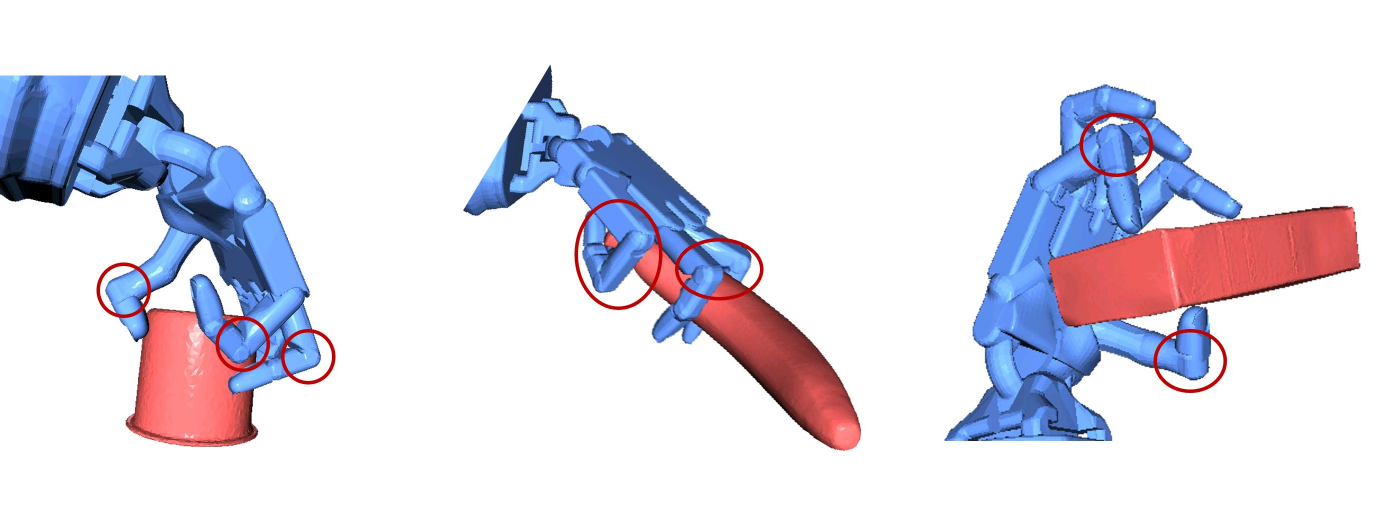}
        \label{fig:forward_vs_reverse_b}
    }
    \caption{Comparison of the ForwardPolicy and our RSPolicy. \textbf{(a)} Mean success rates over five random seeds; shaded bands are bootstrap 95\% CIs; curves and bands are smoothed with a 0.8 exponential moving average. RSPolicy converges faster and more stably. \textbf{(b)} Kinematic anomalies of the ForwardPolicy. The ForwardPolicy frequently exploits simulation loopholes to reach the object, resulting in unnatural hand configurations and joint hyper-extensions (red circles) that are hazardous to physical hardware.}
    \label{fig:forward_vs_reverse}
\end{figure}

\begin{table}[t]
\centering
\caption{Quantitative Comparison of Trajectory Synthesis Policies.}
\label{tab:policy_comparison}
\resizebox{\columnwidth}{!}{
\begin{tabular}{@{}lccc@{}}
\toprule
\textbf{Method} & \textbf{Training Time $\downarrow$} & \textbf{Valid Retention Rate (\%) $\uparrow$} & \textbf{EJPR (\%) $\downarrow$} \\
\midrule
ForwardPolicy & 12.4 hours & 68.1 & 67.9 \\
\textbf{RSPolicy (Ours)} & \textbf{5.3 hours} & \textbf{89.2} & \textbf{23.3} \\
\bottomrule
\end{tabular}
}
\end{table}

\subsection{Reverse vs. ForwardPolicy Training}

To evaluate the Reverse Trajectory Strategy (RTS), we compare our reverse-planning approach (\textbf{RSPolicy}) with a conventional forward-reaching RL baseline (denoted as the \textbf{ForwardPolicy}). Both policies use identical network architectures, PPO hyperparameters, and safety constraints (e.g., penalties for self-collision and joint-limit violations). The ForwardPolicy adopts the dense reward formulation from the forward grasping setup in UniGraspTransformer~\cite{wang2025unigrasptransformer}, whereas RSPolicy uses our dual-target retreat shaping; thus, their task rewards differ. Both approaches train a single unified policy across the diverse objects sourced from DexGraspNet.

\textbf{1) Training Efficiency:} 
As illustrated in Fig.~\ref{fig:forward_vs_reverse_a} and quantitatively summarized in Table~\ref{tab:policy_comparison}, the ForwardPolicy exhibits unstable training and high variance under this setup. Despite its dense reward formulation, the policy encounters deceptive local optima and discontinuous contact dynamics in the high-DoF space. RSPolicy converges more rapidly with a stable learning curve, requiring 5.3 hours of training on a single NVIDIA RTX 4090 GPU, compared with over 12.4 hours for the ForwardPolicy, which does not reach stable convergence within the reported training period.

\textbf{2) Synthesis Yield:} 
Beyond training efficiency, a scalable data engine must reliably generate valid motions with high yield. We define the \textit{Valid Retention Rate} as the primary metric for synthesis yield. This metric represents the percentage of generated trajectories that successfully complete the motion sequence while strictly adhering to the force and safety thresholds defined in our post-synthesis filtering pipeline. When evaluated on unseen RealDex objects, RSPolicy achieves a retention rate of \textbf{89.2\%}, compared with 68.1\% for the ForwardPolicy (Table~\ref{tab:policy_comparison}).

\textbf{3) Kinematic Feasibility:} 
The retained trajectories must also remain executable on physical hardware. The ForwardPolicy frequently exploits simulation loopholes to maximize task rewards, yielding unnatural hand configurations and joint hyper-extensions (Fig.~\ref{fig:forward_vs_reverse_b}). To quantify these behaviors, we propose the \textit{Extreme Joint Proximity Rate (EJPR)}, defined as the average per-frame proportion of joints operating within 5\% of their physical limits. Operating near these kinematic boundaries increases mechanical wear and the risk of control singularities. Among the retained sequences, the ForwardPolicy has an EJPR of 67.9\%, whereas RTS reduces the EJPR to \textbf{23.3\%} by planning backward from verified static grasps (Table~\ref{tab:policy_comparison}).

\subsection{DexGS: Spatiotemporal Diversity}

The \textbf{DexGS} dataset comprises 5~million dynamic sequences over $5{,}355$ objects.
Beyond scale, RTS treats each verified terminal grasp as a kinematic seed and synthesizes multiple divergent approach trajectories that vary in path length and approach vector.
These sequences supply the temporal structure that static grasp sets lack; we next quantify how broadly their approach initializations cover object-centric pose space.

Concretely, we take the object-frame wrist pose at the first frame of each successful trajectory as the approach initialization and compare DexGS against RealDex~\cite{liu2024realdex} and GraspXL~\cite{zhang2024graspxl} at equal size ($N{=}4000$).
Orientation is measured by the SO(3) geodesic $d{=}2\arccos|\langle q_i,q_j\rangle|$ on unit quaternions, and approach direction by the angle between object-frame unit wrist vectors on $S^2$; start radius is omitted because standoff conventions differ across corpora.
Clumping is summarized by nearest-neighbour distance and holes by a coverage radius against $M{=}2{\times}10^{4}$ uniform probes, both reported as ratios to a same-$N$ uniform baseline (Haar on SO(3); uniform on $S^2$).
DexGS and RealDex use a Shadow Hand, while GraspXL uses an Allegro Hand, so we score each dataset by its own coverage of SO(3) and $S^2$ against a uniform baseline.

As shown in Table~\ref{tab:pose_coverage}, DexGS remains broadly distributed under this comparison: it lies closest to the uniform baseline on rotation (NN/base $0.94$, cov./base $1.28$) and near the direction baseline as well (NN/base $0.97$, cov./base $1.23$).
RealDex is strongly concentrated: $73.4\%$ of samples lie within $5^\circ$ of another point, compared with $17.8\%$ for DexGS and $13.0\%$ for the uniform baseline.
GraspXL is slightly closer to uniform on approach direction, yet leaves the largest holes on SO(3). This broader and less redundant coverage supplies successful approaches from a wider range of object-centric wrist poses, providing the initialization diversity that the downstream pre-training draws on.

\begin{table}[t]
\centering
\caption{First-Frame Object-Centric Pose Coverage at Equal Size ($N{=}4000$).}
\label{tab:pose_coverage}
\begin{tabular}{lccc}
\toprule
Metric & DexGS & RealDex~\cite{liu2024realdex} & GraspXL~\cite{zhang2024graspxl} \\
\midrule
Rot.\ NN/base ($\to 1$) & $\mathbf{0.94}$ & $0.50$ & $0.73$ \\
Rot.\ cov./base ($\to 1$) & $\mathbf{1.28}$ & $2.86$ & $4.74$ \\
Dir.\ NN/base ($\to 1$) & $0.97$ & $0.74$ & $\mathbf{0.99}$ \\
Dir.\ cov./base ($\to 1$) & $1.23$ & $3.28$ & $\mathbf{1.12}$ \\
\midrule
Dup.\ ${<}5^\circ$ (\%) $\downarrow$ & $\mathbf{17.8}$ & $73.4$ & $37.5$ \\
\bottomrule
\end{tabular}
\vspace{-0.15cm}
\end{table}

\subsection{Effectiveness of Dataset Pre-training}

\subsubsection{Experiment Setup and Metrics}
While our proposed DexGS dataset provides large-scale, physically plausible grasping sequences, it is synthesized in simulation. To bridge the sim-to-real gap, we evaluate its utility through a standard pre-training and fine-tuning scheme using MotionNet~\cite{liu2024realdex}. The model is first pre-trained for 800 epochs on a random DexGS subset of approximately 250K trajectories from 200 randomly selected objects. It is then fine-tuned for 1000 epochs on 100\%, 50\%, or 25\% of RealDex (full set: 4{,}971 human-demonstration trajectories from 52 objects), while \textit{RealDex (Scratch)} is trained from scratch for 1000 epochs on the full set; all of these runs use the same optimizer settings and a batch size of 640, and both fine-tuning and Scratch schedules reach convergence. On the RealDex test set, each rollout is conditioned on the terminal grasp from the held-out sequence and starts from its first-frame hand-base pose, with all 24 finger joints fully open; the model then predicts the subsequent base trajectory and joint angles.

We evaluate performance using four metrics: 1) \textbf{Success Rate (SR)}: the percentage of final grasps securing the object against six gravity directions ($\text{Succ}_6$) or at least one ($\text{Succ}_1$) in SAPIEN; 2) \textbf{Geom.\ Safety}: the proportion of successful sequences with $<1$~cm mesh interpenetration on every frame; 3) \textbf{Safe Success Rate (SSR)}: $\text{SR} \times \text{Geom.\ Safety}$, which strictly measures grasps that are simultaneously successful and physically plausible; 4) \textbf{Penetration Depth (Pen)}: the mean maximum per-frame interpenetration of successful grasps.

\begin{table*}[!t]
  \centering
  \caption{Evaluation Results on the RealDex Test Set.}
  \resizebox{2.0\columnwidth}{!}{
  \begin{tabular}{l | cccc | cccc}
    \toprule
    \multirow{2}{*}{\textbf{Training Scheme}} & \multicolumn{4}{c|}{$\text{\textbf{Succ}}_6$} & \multicolumn{4}{c}{$\text{\textbf{Succ}}_1$} \\
    \cmidrule(lr){2-5} \cmidrule(lr){6-9}
    & \textbf{SR (\%)} $\uparrow$ & \textbf{Geom.\ Safety (\%)} $\uparrow$ & \textbf{SSR (\%)} $\uparrow$ & \textbf{Pen (cm)} $\downarrow$ & \textbf{SR (\%)} $\uparrow$ & \textbf{Geom.\ Safety (\%)} $\uparrow$ & \textbf{SSR (\%)} $\uparrow$ & \textbf{Pen (cm)} $\downarrow$ \\
    \midrule
    RealDex (Scratch)
      & $36.20_{\pm 2.23}$  & $13.86_{\pm 4.85}$  & $5.02$  & $2.90_{\pm 0.91}$
      & $51.40_{\pm 1.50}$  & $14.87_{\pm 4.30}$  & $7.64$  & $2.73_{\pm 0.47}$ \\
    \midrule
    DexGS $\rightarrow$ RealDex (100\%)
      & $36.60_{\pm 2.42}$  & $\mathbf{34.83_{\pm 4.27}}$  & $\mathbf{12.75}$  & $\underline{2.15_{\pm 0.83}}$
      & $54.60_{\pm 1.62}$  & $\mathbf{34.30_{\pm 4.64}}$  & $\mathbf{18.73}$  & $\underline{1.88_{\pm 0.51}}$ \\
    DexGS $\rightarrow$ RealDex (50\%)
      & $\underline{38.80_{\pm 0.75}}$  & $\underline{27.83_{\pm 1.93}}$  & $\underline{10.80}$  & $\mathbf{1.78_{\pm 0.59}}$
      & $\underline{55.00_{\pm 2.61}}$  & $\underline{27.25_{\pm 2.68}}$  & $\underline{14.99}$  & $\mathbf{1.74_{\pm 0.48}}$ \\
    DexGS $\rightarrow$ RealDex (25\%)
      & $36.20_{\pm 2.32}$  & $21.64_{\pm 4.46}$  & $7.83$  & $2.33_{\pm 1.23}$
      & $53.60_{\pm 1.50}$  & $20.86_{\pm 3.93}$  & $11.18$  & $2.07_{\pm 0.68}$ \\
    DexGS (Pre-train only)
      & $\mathbf{47.40_{\pm 1.85}}$  & $15.50_{\pm 4.12}$  & $7.35$  & $2.46_{\pm 0.48}$
      & $\mathbf{61.00_{\pm 1.90}}$  & $17.68_{\pm3.28}$  & $10.78$  & $2.27_{\pm 0.40}$ \\
    \bottomrule
  \end{tabular}
  }
  \label{tab:model_comparison}
\end{table*}

\subsubsection{Comparative Results} 
Table~\ref{tab:model_comparison} isolates the utility of training data by evaluating a fixed MotionNet architecture across various training schemes. The results yield three primary conclusions:
\textbf{Impact of Synthetic Pre-training:} Pre-training on DexGS (\textit{DexGS $\rightarrow$ RealDex (100\%)}) outperforms the \textit{RealDex (Scratch)} baseline. SSR under $\text{Succ}_6$ increases from 5.02\% to 12.75\%, and Geom.\ Safety increases from 13.86\% to 34.83\%.
\textbf{Data Efficiency:} Under the matched 1000-epoch fine-tuning schedule above, DexGS pre-training reduces dependency on real-world data. Fine-tuning with 25\% or 50\% of RealDex yields SSRs (7.83\% and 10.80\%) that exceed the 100\% scratch baseline (5.02\%). Even without fine-tuning, \textit{DexGS (Pre-train only)} already slightly exceeds Scratch on Geom.\ Safety ($15.50\%$ vs.\ $13.86\%$ under $\text{Succ}_6$).
\textbf{Zero-Shot Kinematic Robustness:} Evaluated zero-shot, \textit{DexGS (Pre-train only)} achieves the highest raw success rate ($\text{Succ}_6$ SR of 47.40\% vs.\ 36.20\% for Scratch), confirming that pre-training effectively captures global grasp kinematics. Subsequently, fine-tuning on RealDex improves Geometric Safety by leveraging  human demonstrations.

\subsubsection{Object-Count Scaling Ablation} 
Table~\ref{tab:object_scaling} reports how pre-training object count affects downstream results under a matched step budget. We use nested random sets of 100, 200, and 500 objects containing 125{,}605, 248{,}546, and 621{,}713 trajectories, respectively. Each set receives the same $2{\times}10^{5}$ pre-training steps at batch size 640, corresponding to approximately 1019, 515, and 206 epochs, respectively, before fine-tuning on 100\% RealDex using the schedule in Table~\ref{tab:model_comparison}. As coverage expands, SR decreases modestly, whereas Geom.\ Safety rises and SSR improves under both evaluation criteria. A fixed step budget allocates fewer gradient updates per object and may under-fit individual geometries, yet the model still learns diverse safe-contact trajectories. Increasing the diversity of DexGS pre-training data therefore improves the fine-tuned SSR.

\begin{table}[t]
\centering
\caption{Object-Count Scaling Ablation.}
\label{tab:object_scaling}
\resizebox{\columnwidth}{!}{
\begin{tabular}{@{}l ccc ccc@{}}
\toprule
& \multicolumn{3}{c}{$\text{\textbf{Succ}}_6$} & \multicolumn{3}{c}{$\text{\textbf{Succ}}_1$} \\
\cmidrule(lr){2-4} \cmidrule(lr){5-7}
\textbf{Objects} & \textbf{SR} $\uparrow$ & \textbf{Geom.\ Safety} $\uparrow$ & \textbf{SSR} $\uparrow$ & \textbf{SR} $\uparrow$ & \textbf{Geom.\ Safety} $\uparrow$ & \textbf{SSR} $\uparrow$ \\
\midrule
100 & $36.0_{\pm 2.0}$ & $27.1_{\pm 5.1}$ & $9.8$ & $55.8_{\pm 2.9}$ & $26.3_{\pm 5.9}$ & $14.7$ \\
200 & $33.2_{\pm 3.7}$ & $32.2_{\pm 5.3}$ & $10.7$ & $50.4_{\pm 2.6}$ & $32.1_{\pm 4.1}$ & $16.2$ \\
500 & $31.8_{\pm 2.9}$ & $34.3_{\pm 4.0}$ & $10.9$ & $50.4_{\pm 1.5}$ & $34.2_{\pm 3.0}$ & $17.2$ \\
\bottomrule
\end{tabular}
}
\vspace{-0.2cm}
\end{table}

\subsection{Real-World Experiments}
To validate our method, we conduct tabletop grasping and human-to-robot handover experiments on a 6-DoF UR10e arm with a 24-DoF Shadow Hand. The sequence model takes a complete object point cloud as input. With a single camera we cannot observe the full surface, so we estimate the object 6D pose with FoundationPose~\cite{wen2024foundationpose} on YCB objects~\cite{YCBdataset} and sample the point cloud from the posed mesh. Each predicted hand-base pose is mapped to arm joints by frame-wise Inverse Kinematics (IK). Each trial begins from an approximate arm pose that faces the object at a moderate distance, with all finger joints set to zero (open); the sequence model then generates the approach.

Data-driven grasping often yields mere surface contact lacking the inward forces required for stable lifting, necessitating complex force controllers~\cite{wei2024dro}. We compensate with a short open-loop \emph{velocity} extrapolation of the finger joints. Near the end of the approach, we identify a terminal plateau when the joint-angle variance in the current prediction chunk falls below $1\times10^{-4}$. Once this condition is met, we freeze the arm joints $\mathbf{q}^{\mathrm{a}}_{t}$ and extrapolate only the hand joints.

The extrapolation velocity is estimated from the preceding prediction chunk. Let $t_{\mathrm{prev}}$ denote the final frame of the preceding chunk. From its last $M$ hand-joint increments,
\begin{equation}
    \mathbf{v}_{t_{\mathrm{prev}}-j} = \mathbf{q}^{\mathrm{h}}_{t_{\mathrm{prev}}-j} - \mathbf{q}^{\mathrm{h}}_{t_{\mathrm{prev}}-j-1}, \qquad j=0,\ldots,M-1,
\end{equation}
we estimate the per-joint closing velocity as
\begin{equation}
    \hat{\mathbf{v}} = \left( \tfrac{1}{M} \sum_{j=0}^{M-1} \left|\mathbf{v}_{t_{\mathrm{prev}}-j}\right| \right) \odot \operatorname{sgn}\left( \sum_{j=0}^{M-1} \operatorname{sgn}\left(\mathbf{v}_{t_{\mathrm{prev}}-j}\right) \right),
\end{equation}
where $\odot$, $|\cdot|$, and $\operatorname{sgn}(\cdot)$ denote element-wise multiplication, absolute value, and sign functions, respectively. Starting from the current measured hand configuration $\mathbf{q}^{\mathrm{h}}_{t}$, we form the target configuration
\begin{equation}
    \mathbf{q}^{\mathrm{h}}_{\mathrm{tgt}} = \operatorname{clip}\left(\mathbf{q}^{\mathrm{h}}_{t} + E\hat{\mathbf{v}};\, \mathbf{q}_{\min}, \mathbf{q}_{\max}\right),
\end{equation}
and command $\mathbf{q}_{\mathrm{cmd}} = [\mathbf{q}^{\mathrm{a}}_{t};\, \mathbf{q}^{\mathrm{h}}_{\mathrm{tgt}}]$ after joint-space interpolation. For all objects we use $M{=}5$, $E{=}8$, and a fixed $5\,\mathrm{Hz}$ command rate (matched to our FoundationPose loop at about $6\,\mathrm{Hz}$). The horizon $E$ trades off two effects: too small a value leaves only light contact and the object slips, while too large a value risks excessive force that could damage the hardware. We fix $E{=}8$ from the real-robot horizon ablation reported below, and cap it there for hardware safety. The sequence model predicts kinematics rather than contact forces, so this step remains open-loop; with tactile sensing, terminal force or impedance control could replace it.

For deployment, we initialize from the goal-conditioned MotionNet fine-tuned on 100\% RealDex (\textit{DexGS $\rightarrow$ RealDex (100\%)} in Table~\ref{tab:model_comparison}), adapt it into a goal-free CVAE, and re-train on the combined DexGS ($\approx$250K) and RealDex training data (100\%). The adaptation reuses the PointNet object encoder, decoupled state encoding, Transformer decoder, and action head; it removes the target-grasp input, adds a latent branch trained with a KL objective, and then updates all parameters on this combined dataset. During training the latent encoder maps future approach frames into a low-dimensional latent space to learn the posterior; at inference the decoder samples latent codes from a standard normal prior and generates trajectories from the current hand proprioception and object state. The training sequences carry no explicit stop label; each trajectory is instead padded by repeating its final frame over the last prediction chunk, so the model learns to output a nearly constant pose once the terminal grasp is reached---the plateau that the joint-angle variance test above detects.

\begin{figure}[t]
    \centering
    \includegraphics[width=\columnwidth]{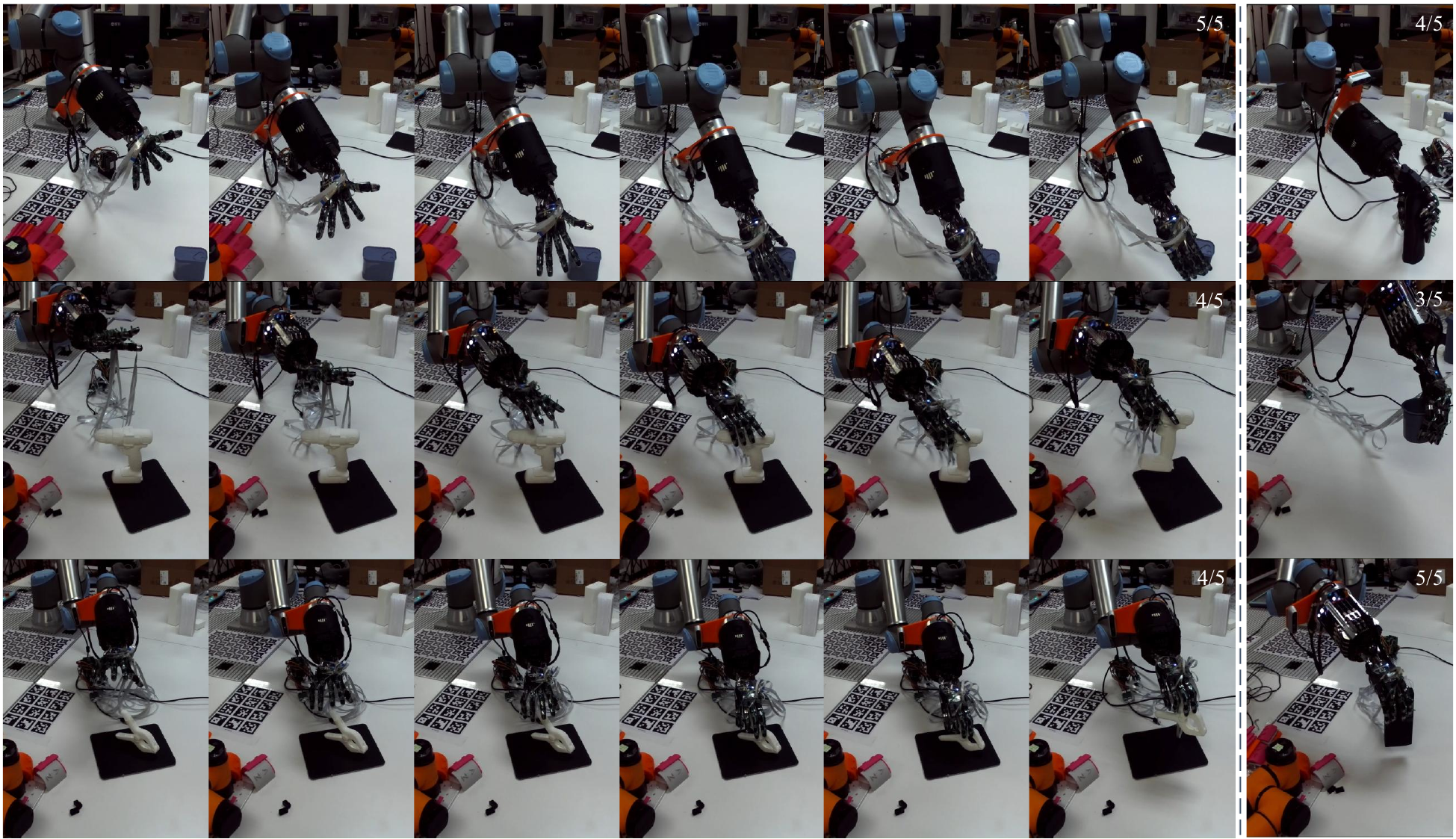}
    \caption{Real-world tabletop execution. Left: approaching trajectories subsampled to 6 frames; right: final lifting poses. Annotations show success counts per object.}
    \label{fig:real_world_desktop_grasp}
    \vspace{-0.2cm}
\end{figure}

\textbf{Tabletop Object Grasping: }
The table is a collision hazard, so for each scene we draw 128 candidate approach trajectories from the goal-free generator (one per latent code sampled from the prior), validate them in SAPIEN for collisions and kinematic feasibility, and execute one validated trajectory on the real robot. A trial counts as success if the hand lifts the object stably. On 6 geometrically varied YCB objects with 5 trials each, we obtain $25/30$ ($83.3\%$, Wilson 95\% CI $[66.4\%,\,92.7\%]$; Fig.~\ref{fig:real_world_desktop_grasp}).

\textbf{Human-to-Robot Handover: }
In handover, the object is held in free space by the human, so the generator runs online without the simulation filter, producing an approach trajectory at each step. 

\begin{figure}[!t]
    \centering
    \includegraphics[width=\columnwidth]{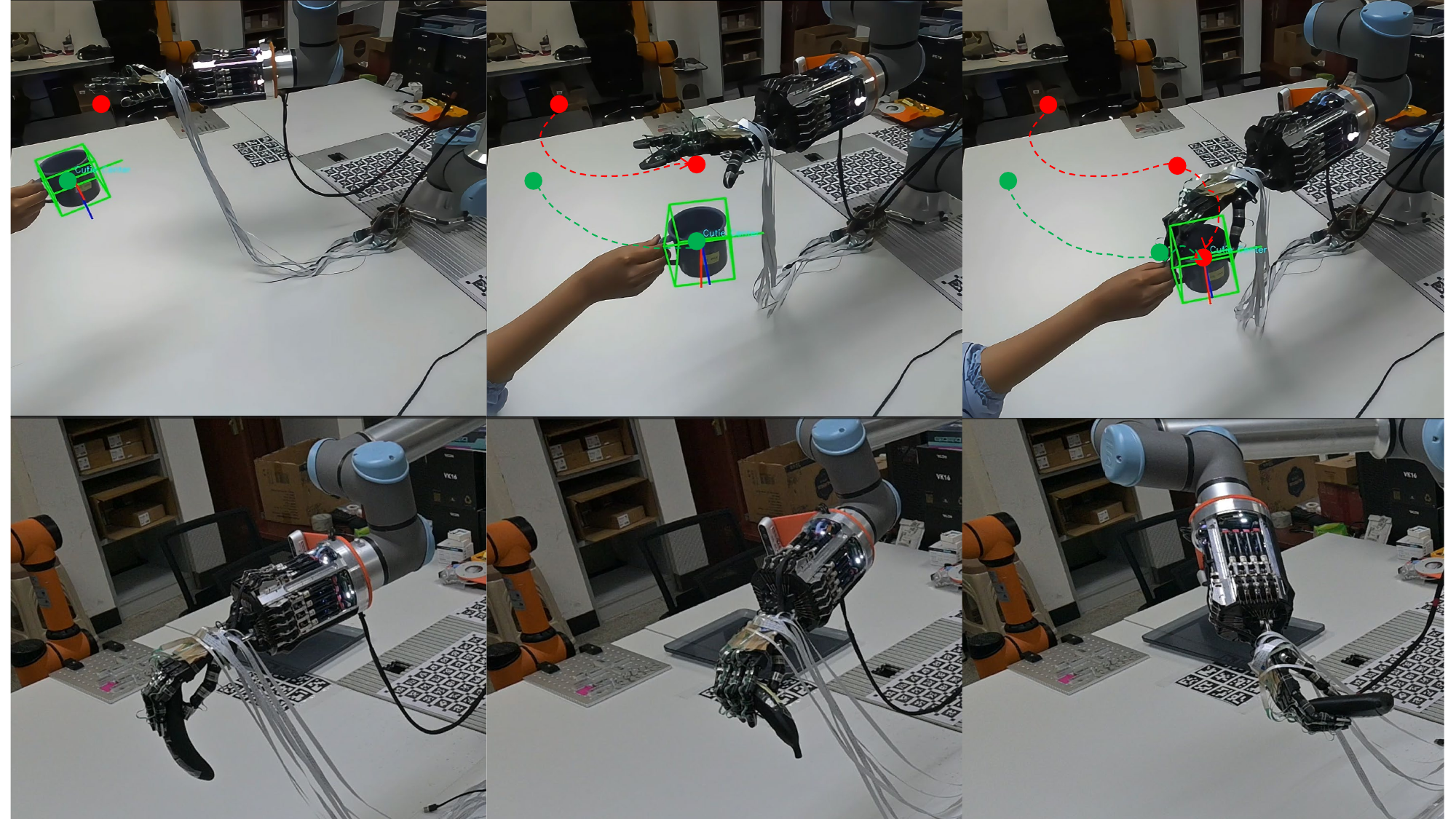}
    \caption{Real-world human-to-robot handover experiments. The top row demonstrates dynamic tracking as the object moves. The bottom row shows adaptive grasps for the same object in three orientations.}
    \label{fig:real_world_human_to_robot}
    \vspace{-0.2cm}
\end{figure}

As illustrated in Fig.~\ref{fig:real_world_human_to_robot}, the model tracks moving objects and produces grasps for varying spatial poses. Evaluated on 9 objects with 12 attempts each (3 for dynamic tracking, and 9 for static poses), we obtain $82/108$ ($75.9\%$, Wilson 95\% CI $[67.1\%,\,83.0\%]$).

\textbf{Horizon Ablation:}
We use this online handover setting to ablate the horizon $E$ introduced above, varying only $E$ on 5 objects with 3 trials each ($N{=}15$): grasp success rises from $2/15$ at $E{=}0$ (no extrapolation) to $6/15$ at $E{=}4$ and $11/15$ at $E{=}8$. The predicted contact alone ($E{=}0$) rarely lifts the object; the terminal over-closure supplies the missing load, which sets the lower bound on $E$, while the upper bound is capped for hardware safety, giving $E{=}8$.

\section{Conclusion and Future Work}
In this paper, we presented the Reverse Trajectory Strategy (RTS) and the resulting DexGS dataset to address data scarcity in dynamic dexterous grasping. By reversing the temporal arrow, RSPolicy efficiently synthesizes large-scale, diverse trajectory sequences while preserving verified terminal grasps. We demonstrated that these simulated priors reduce the reliance on costly human demonstrations and transfer to physical hardware for goal-free tabletop grasping and handover. 

While DexGS supplies robust global reach-and-grasp kinematics, synthesizing human-like near-contact deceleration and cautious compliance entirely in simulation remains an ongoing challenge. Future work may incorporate contact-aware velocity scheduling into the reverse synthesis pipeline to close this zero-shot safety gap, and replace open-loop finger velocity extrapolation with tactile-driven force or impedance control. Additionally, because our deployed policy currently requires a complete object point cloud sampled from a posed mesh, physical trials remain restricted to known geometries. Shifting from mesh-conditioned representations to partial single-view point clouds or direct RGB observations will remove this constraint and enable large-scale open-world evaluation.

\bibliographystyle{IEEEtran}
\IEEEtriggeratref{10}
\IEEEtriggercmd{\balance}
\bibliography{reference}


\end{document}